\documentclass{article}
\usepackage{acra}
\usepackage{amsmath,amssymb,amsfonts}
\usepackage{graphicx}
\usepackage{booktabs}
\usepackage{xcolor}
\usepackage{url}
\usepackage{algorithm}
\usepackage{algorithmic}
\usepackage{tikz}
\usepackage[font=small]{caption}% ACRA: 9-point captions (\small = 9 pt in acra.sty)
\usetikzlibrary{shapes.geometric,arrows.meta,positioning,fit,backgrounds,calc}
\usepackage[hidelinks]{hyperref}% the published PDF was built with hyperref (clickable citations and URLs)
\graphicspath{{figures/}}
\newcommand{\tabnote}[1]{\par\vspace{1.5pt}{\raggedright\scriptsize #1\par}}
\newcommand{\Tpp}{FPFH+TEASER++}
\newcommand{\meth}{DRG}
\newcommand{\tst}[1]{#1$^{\S}$}
\newcommand{\etal}{\textit{et al.}}
\newcommand{\Pbase}{\meth{} w/o gate \& fusion}
\tikzset{
  blk/.style={rectangle,draw=black!55,rounded corners=2.5pt,minimum height=21.9pt,minimum width=51.8pt,align=center,font=\fontsize{8}{9.2}\selectfont,inner sep=1pt,fill=white,line width=0.4pt},
  geo/.style={blk},
  rad/.style={blk,fill=red!7,draw=red!55!black,line width=0.6pt},
  inp/.style={blk,fill=black!9,draw=black!45},
  outp/.style={inp},
  arr/.style={-{Stealth[length=4.5pt,width=3.5pt]},line width=0.7pt,draw=black!65},
  dop/.style={-{Stealth[length=4pt,width=3pt]},line width=0.6pt,densely dotted,draw=red!60!black},
}
\newcommand{\stage}[1]{\textbf{#1}}
\makeatletter
\let\oldthebibliography\thebibliography
\renewcommand{\thebibliography}[1]{\oldthebibliography{#1}\setlength{\itemsep}{0pt}\setlength{\parsep}{0pt}}
\makeatother

\title{4D Radar Scan-to-Scan Registration using\\Doppler Translation Fusion}
\author{
Van Minh Duc Nguyen,
Tiancheng Li,
Zhenzi Li,
Alen Alempijevic,
Shoudong Huang\\[0.5em]
\textit{University of Technology Sydney, Sydney, NSW, Australia}\\
\texttt{VanMinhDuc.Nguyen@student.uts.edu.au}
}

\begin{document}

\maketitle

\begin{abstract}
4D imaging radar works in adverse conditions, but its sparse, noisy scans are hard to register, and geometric pipelines ignore two radar-native cues, Doppler velocity and radar cross section (RCS). We present Doppler--RCS Gated Registration (DRG) for consecutive 4D radar scans. DRG estimates each scan's ego-velocity from Doppler and gives every point a weight that measures its consistency with ego-velocity. Each point then gets a 37-dimensional descriptor that combines the geometric Fast Point Feature Histogram (FPFH) with four radar channels. Correspondences are the mutual nearest neighbours in this descriptor space. A Doppler--RCS gate keeps a correspondence only if its source point and its target point agree in RCS and in ego-compensated Doppler residual. RANSAC with Cauchy refinement, each correspondence scaled by the weights of its source and target points, gives the rotation and a geometric translation. This translation is fused with the Doppler-derived translation by inverse-variance weighting. Against state-of-the-art geometric and learned methods, DRG lowers translation error on most sequences at comparable rotation accuracy, mainly through this fusion. The code will be released as open source for the community: \url{https://github.com/minhduc251101/DRG.git}.
\end{abstract}

%======================================================================
\section{Introduction}
\label{sec:intro}

Millimetre-wave imaging radar is robust to rain, fog, dust and darkness~\cite{harlow2024survey}. A 4D imaging radar returns several thousand points ten to twenty times per second~\cite{zhang2023ntu4dradlm,huai2025snail}, each with a position, a signed radial Doppler velocity and a radar cross section (RCS). Registering consecutive scans, the core of radar odometry and Simultaneous localization and mapping~\cite{wu2024efear}, is harder than for LiDAR, owing to degree-level angular resolution~\cite{zhang2023ntu4dradlm}, one to two orders of magnitude fewer points~\cite{palffy2022vod,huai2025snail}, and multipath and speckle~\cite{harlow2024survey}. The accepted training-free remedy, RANSAC~\cite{fischler1981ransac} or the certifiable TEASER++~\cite{yang2021teaser} on FPFH correspondences~\cite{rusu2009fpfh}, uses neither Doppler nor RCS, and TEASER++ is a benchmark for newer radar registration~\cite{li2026gmm}. Prior work uses Doppler for ego-velocity estimation (REVE~\cite{doer2020reve}), inside scan matching (Doppler ICP~\cite{hexsel2022dicp}) and as point weights (RaDiVe~\cite{jung2026radive}), and uses Doppler and RCS as network inputs (CAO-RONet~\cite{li2025caoronet}). However, no method tests Doppler and RCS jointly on descriptor correspondences before a global robust solver, and none averages the closed-form Doppler translation and the geometric translation of the same pair after registration. Trajectory-level comparisons also hide the registration step behind keyframing and loop closure.

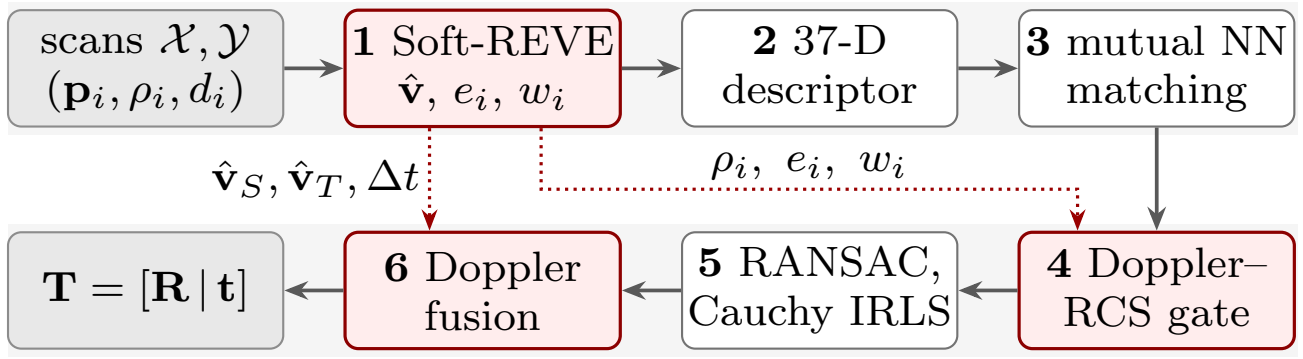
\begin{figure}[t]
\centering
\begin{tikzpicture}[x=1pt,y=1pt]
\def\ca{0}\def\cb{63.43}\def\cc{126.86}\def\cd{190.29}
\def\ry{0}\def\rz{-41.8}
\begin{scope}[on background layer]
  \fill[black!4] (-25.9,12.45) rectangle (216.7,-12.45);
  \fill[black!4] (-25.9,\rz+12.45) rectangle (216.7,\rz-12.45);
\end{scope}
\node[inp]  (raw)  at (\ca,\ry) {scans $\mathcal X,\mathcal Y$\\$(\mathbf p_i,\rho_i,d_i)$};
\node[rad]  (reve) at (\cb,\ry) {\stage{1} Soft-REVE\\$\hat{\mathbf v}$, $e_i$, $w_i$};
\node[geo]  (desc) at (\cc,\ry) {\stage{2} 37-D\\descriptor};
\node[geo]  (nn)   at (\cd,\ry) {\stage{3} mutual NN\\matching};
\node[rad]  (gate) at (\cd,\rz) {\stage{4} Doppler--\\RCS gate};
\node[geo]  (ran)  at (\cc,\rz) {\stage{5} RANSAC,\\Cauchy IRLS};
\node[rad]  (dop)  at (\cb,\rz) {\stage{6} Doppler\\fusion};
\node[outp] (out)  at (\ca,\rz) {$\mathbf T=[\mathbf R\,|\,\mathbf t]$};
\draw[arr] (raw)--(reve); \draw[arr] (reve)--(desc); \draw[arr] (desc)--(nn);
\draw[arr] (nn)--(gate); \draw[arr] (gate)--(ran); \draw[arr] (ran)--(dop); \draw[arr] (dop)--(out);
\draw[dop] ($(reve.south)+(11,0)$) -- ++(0,-11.5) -| ($(gate.north)+(-14.9,0)$)
  node[pos=0.25,above,font=\fontsize{8}{9.2}\selectfont,inner sep=1.5pt] {$\rho_i,\ e_i,\ w_i$};
\draw[dop] ($(reve.south)+(-10,0)$) -- ($(dop.north)+(-10,0)$)
  node[pos=0.5,left,font=\fontsize{8}{9.2}\selectfont,inner sep=1.5pt] {$\hat{\mathbf v}_S,\hat{\mathbf v}_T,\Delta t$};
\end{tikzpicture}
\caption{Overview of \meth{} for one scan pair. Red boxes mark the stages built on Doppler and RCS. Dotted arrows carry the per-return RCS $\rho_i$, residual $e_i$ and weight $w_i$, and the ego-velocities $\hat{\mathbf v}_S,\hat{\mathbf v}_T$, from stage~1 to the gate and the fusion.}
\label{fig:pipeline}
\end{figure}

This paper presents \meth{} (Doppler--RCS gated registration), a training-free method for registering two consecutive 4D radar scans (Figure~\ref{fig:pipeline}), and makes four claims. (i) At radar frame rate, fusing the closed-form Doppler translation with the geometric one, by a weight that depends only on the frame interval, reduces the translation error. At 12~Hz the fused translation is almost all Doppler, so the gain comes from Doppler, and the same fusion gives APDGICP the same accuracy. (ii) The RCS of a static detection is highly repeatable between consecutive frames of the tested radar. A joint RCS and Doppler-residual gate built on this raises correspondence precision and shortens registration for scans 1~second apart, but it does not change the estimated pose. (iii) RANSAC on these correspondences with Cauchy-weighted iteratively reweighted least squares reaches the accuracy of the certifiable geometric pipeline. (iv) Constants fixed on five handcart tuning sets transfer unchanged to driving-speed vehicle sequences of the same radar, with failures no larger than those of \Tpp{} on the few gap-spanning pairs, i.e.\ consecutive scans 3 to 23~seconds apart because of a sensor dropout.

%======================================================================
\section{Related Work}
\label{sec:related}

\textbf{Classical radar registration.} Spinning-radar methods match landmarks~\cite{cen2018precise} or oriented surface points~\cite{adolfsson2023cfear}. NDT~\cite{kung2021ndt} and GICP variants serve automotive and 4D radars. APDGICP, the front end of 4DRadarSLAM~\cite{zhang2023fourdradarslam}, is a GICP~\cite{segal2009gicp} whose per-point covariances model the radar's range and angular accuracy. Barjenbruch \etal~\shortcite{barjenbruch2015joint} register consecutive scans with a joint spatial and Doppler metric. The strong global alternative is FPFH correspondences~\cite{rusu2009fpfh} with TEASER++~\cite{yang2021teaser}.

\textbf{Learned registration.} RaFlow~\cite{ding2022raflow} learns radar scene flow and ego-motion with self-supervision, CAO-RONet~\cite{li2025caoronet} is a supervised odometry network with local completion and a windowed optimiser, and Equi-RO~\cite{han2026equiro} uses an SE(3)-equivariant graph network.

\textbf{Ego-velocity from Doppler.} Kellner \etal~\shortcite{kellner2013instantaneous} and Doer and Trommer~\shortcite{doer2020reve} fit the static-target model to one scan by RANSAC, the latter with a three-point least-squares fit in 3-D~\cite{doer2022revecode}. Later estimators use graduated non-convexity~\cite{zhuang2023iriom}, reweighted least squares~\cite{han2026equiro} or clustering~\cite{wu2024efear}. \meth{} replaces the hard inlier set of the original estimator by a continuous weight.

\textbf{Doppler and RCS in correspondence selection.} Doppler ICP~\cite{hexsel2022dicp}, developed for FMCW LiDAR, prunes nearest-neighbour matches whose Doppler contradicts the motion, Doppler Correspondence~\cite{kim2025dopplercorr} matches by a range--Doppler invariant, and RaDiVe~\cite{jung2026radive} weights points by their Doppler discrepancy. PE-RIO~\cite{huang2024perio} and DGRO~\cite{guo2024dgro} bound data association by RCS, Radar4Motion~\cite{kim2025radar4motion} weights scan-to-submap matching by it, ClaRO~\cite{furuno2026claro} fuses Doppler and RCS cues in a weighted ICP, VGC-RIO~\cite{xiang2025vgcrio} matches by a distance--RCS histogram, and Amodeo \etal~\shortcite{amodeo2026rcs} add RCS to Gaussian scan matching. These methods act inside a local scan-matching loop, and VGC-RIO thresholds descriptor matches by RCS alone. None tests RCS and Doppler jointly on descriptor correspondences before a global robust solver, or quantifies the frame-to-frame repeatability of RCS that such a test needs. Appending non-geometric channels to the descriptor is established for LiDAR and RGB-D registration~\cite{servos2017mcgicp}.

\textbf{Doppler-derived translation.} The ego-velocity times the frame interval is only an initial guess in EFEAR-4D~\cite{wu2024efear}, the moment-based registration of Li \etal~\shortcite{li2026gmm} and Equi-RO~\cite{han2026equiro}. Two methods also use Doppler in the final estimate: RaDiVe adds the Doppler translation as a regulariser inside NDT at low speed~\cite{jung2026radive}, and DGRO fuses Doppler-IMU and scan-matching factors in a factor graph~\cite{guo2024dgro}. \meth{} instead averages the two closed-form translations of the pair after registration, with a weight set by the frame interval.

%======================================================================
\section{Method}
\label{sec:method}
% Figures 2 and 3 are issued here (start of Section 3) so that the two-column float lands on the page
% that Sections 3.1-3.6 refer to it from: a figure* can only appear at the top of a page AFTER the
% point where it is issued.
\begin{figure*}[t]
\centering
\begin{minipage}[t]{0.596\textwidth}
\centering
\includegraphics[width=\linewidth]{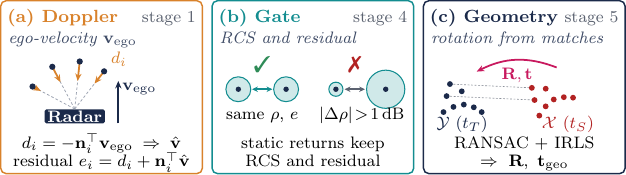}
\caption{Cues of \meth{}: (a)~ego-velocity $\mathbf v_{\rm ego}$~\protect\cite{doer2020reve}, (b)~gate expressed in~\eqref{eq:gate}, (c)~RANSAC and Cauchy IRLS shown in~\eqref{eq:cauchy}.}
\label{fig:cues}
\end{minipage}\hfill
\begin{minipage}[t]{0.380\textwidth}
\centering
\includegraphics[width=\linewidth]{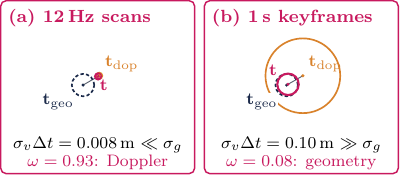}
\caption{Doppler translation fusion as shown in~\eqref{eq:fusion}. Disc radii are standard deviations ($\sigma_g=0.03$~m).}
\label{fig:fusion}
\end{minipage}
\end{figure*}

\begin{algorithm}[t]
\caption{\meth{}: registration of one scan pair}
\label{alg:drg}
\scriptsize
\begin{algorithmic}[1]
\REQUIRE source scan $\mathcal X$ (time $t_S$, frame $S$), target scan $\mathcal Y$ (time $t_T$, frame $T$), returns $(\mathbf p_i,\rho_i,d_i)$, $\Delta t=t_S-t_T$, $\tau_\rho=1$~dB, $\tau_e=0.01$~m/s, $\alpha=0.5$, $c=0.1$~m, $r_{\max}=0.3$~m, $\sigma_v=0.10$~m/s, $\sigma_g=0.03$~m
\ENSURE $\mathbf T=[\mathbf R\,|\,\mathbf t]$ mapping $\mathcal X$ into the frame $T$ of $\mathcal Y$
\FORALL{$(\mathcal P,F)\in\{(\mathcal X,S),(\mathcal Y,T)\}$}
\STATE keep returns with $0.25\le\|\mathbf p_i\|\le100$ m, $\rho_i>0$ dB, $|{\rm az}|\le75^\circ$, $|{\rm el}|\le45^\circ$
\STATE $\hat{\mathbf v}_F\gets$ three-point RANSAC least squares on $d_i=-\mathbf n_i^\top\mathbf v$~\cite{doer2020reve,doer2022revecode} (outlier prob.\ 0.4, success 0.9999, inlier 0.15 m/s), refit on inliers
\STATE $e_i\gets d_i+\mathbf n_i^\top\hat{\mathbf v}_F$,\ $\sigma\gets{\rm clip}(1.4826\,{\rm med}|e|,0.10,0.15)$,\ $w_i\gets e^{-e_i^2/2\sigma^2}$, or $w_i\gets1$ if $\|\hat{\mathbf v}_F\|<0.05$ m/s
\STATE $\mathbf f_i\gets\big[(1-\alpha)\,\tfrac{\mathbf f^{\rm geo}_i}{\|\mathbf f^{\rm geo}_i\|},\ \alpha\,\tfrac{\mathbf f^{\rm rad}_i}{\|\mathbf f^{\rm rad}_i\|}\big]$ with $\mathbf f^{\rm geo}_i$ the 33-D FPFH (normals 0.2 m, radius 0.5 m) and $\mathbf f^{\rm rad}_i=[w_i,\rho_i,n_{0.3}(\mathbf p_i),z_i]$ z-scored, clipped to $\pm5$
\ENDFOR
\STATE $\mathcal C\gets$ mutual nearest neighbours of $\{\mathbf f_i\}_{i=1}^{N}$ and $\{\mathbf f_j\}_{j=1}^{M}$ in $\mathbb R^{37}$
\STATE $\mathcal C_g\gets\{(i,j)\in\mathcal C:\ |\rho_i-\rho_j|\le\tau_\rho\ \wedge\ |e_i-e_j|\le\tau_e\}$
\STATE $w_{ij}\gets\sqrt{w_iw_j}\,e^{-(\rho_i-\rho_j)^2/2\tau_\rho^2}\,e^{-(e_i-e_j)^2/2\tau_e^2}$
\FOR{trial $=1,\dots,40$ (seeded)}
\STATE $\mathbf T_0\gets$ correspondence RANSAC on $\mathcal C_g$ (3 points, edge-length check 0.9, inlier 0.3 m, $5\times10^4$ iterations, confidence 0.999), rejected if $\|\mathbf t\|>5$ m or roll/pitch $>10^\circ$
\FOR{10 iterations}
\STATE $r_{ij}\gets\|\mathbf R\mathbf p_i+\mathbf t-\mathbf p_j\|$,\ $\omega_{ij}\gets w_{ij}/(1+(r_{ij}/c)^2)$, and $\omega_{ij}\gets0$ if $r_{ij}>r_{\max}$
\STATE $(\mathbf R,\mathbf t)\gets$ SVD fit~\cite{arun1987,umeyama1991} on $\mathcal C_g$ with weights $\omega_{ij}$
\ENDFOR
\ENDFOR
\STATE $(\mathbf R,\mathbf t_{\rm geo})\gets$ trial with the most inliers (ties: lowest weighted RMSE)
\STATE $\mathbf t_{\rm dop}\gets\tfrac12(\hat{\mathbf v}_T+\mathbf R\hat{\mathbf v}_S)\,\Delta t$
\STATE $\omega\gets(\sigma_v\Delta t)^{-2}\big/\big((\sigma_v\Delta t)^{-2}+\sigma_g^{-2}\big)$
\STATE $\mathbf t\gets\omega\,\mathbf t_{\rm dop}+(1-\omega)\,\mathbf t_{\rm geo}$
\RETURN $[\mathbf R\,|\,\mathbf t]$
\end{algorithmic}
\end{algorithm}

Figure~\ref{fig:pipeline} shows the six stages of \meth{}. Stages 1 and 2 process each scan on its own, and stages 3 to 6 process the pair. Stages 1, 4 and 6 (red in Figure~\ref{fig:pipeline}) are built on Doppler and RCS, and stage~2 adds the RCS and the stage-1 weight to the descriptor. Algorithm~\ref{alg:drg} lists the same steps with every constant, and Sections~\ref{sec:problem} to~\ref{sec:fusion} explain each stage.

\subsection{Problem formulation and notation}
\label{sec:problem}
Let $\mathcal X=\{\mathbf x_i\}_{i=1}^{N}$ (source) and $\mathcal Y=\{\mathbf y_j\}_{j=1}^{M}$ (target) be two consecutive scans acquired at times $t_S>t_T$, with $\Delta t=t_S-t_T$. Each return $\mathbf x_i=(\mathbf p_i,\rho_i,d_i)$, and likewise $\mathbf y_j$, has a position $\mathbf p_i\in\mathbb R^3$ in the sensor frame of its scan ($S$ for $\mathcal X$, $T$ for $\mathcal Y$), an RCS $\rho_i$ in dB and a Doppler velocity $d_i$ in m/s. A static point $\mathbf p^S$ in the source frame has the target-frame coordinates $\mathbf p^T=\mathbf R\,\mathbf p^S+\mathbf t$ with $\mathbf R\in SO(3)$ and $\mathbf t\in\mathbb R^3$, so a correct correspondence $(i,j)$ satisfies $\mathbf p_j=\mathbf R\mathbf p_i+\mathbf t$. The Doppler value is the signed range rate, not compensated for the sensor's own motion~\cite{palffy2022vod}. With $\mathbf n_i=\mathbf p_i/\|\mathbf p_i\|$ and sensor velocity $\mathbf v$, a static target satisfies
\begin{equation}
d_i=-\mathbf n_i^\top\mathbf v+\varepsilon_i ,
\label{eq:doppler}
\end{equation}
with noise $\varepsilon_i$. Moving objects and multipath ghosts violate~\eqref{eq:doppler}. They are rejected by the robust ego-velocity fit~\cite{kellner2013instantaneous,doer2020reve} (Figure~\ref{fig:cues}a) and down-weighted by the confidence of Equation~\eqref{eq:weights}. The task is to estimate $\mathbf T=[\mathbf R\,|\,\mathbf t]\in SE(3)$ from the two scans alone.

\subsection{Soft-REVE (soft residual ego-velocity estimation)}
\label{sec:reve}
The ego-velocity $\hat{\mathbf v}$ of each scan is fitted to~\eqref{eq:doppler} by the three-point RANSAC least-squares scheme of Doer and Trommer~\shortcite{doer2020reve}, with the default parameters of its implementation~\cite{doer2022revecode} and a refit on the inliers (Algorithm~\ref{alg:drg}, lines 2--3). Instead of discarding the outliers, every return receives a residual and a confidence weight
\begin{equation}
e_i=d_i+\mathbf n_i^\top\hat{\mathbf v},\qquad w_i=\exp\!\big(-e_i^2/2\sigma^2\big),
\label{eq:weights}
\end{equation}
with $w_i=1$ at standstill ($\|\hat{\mathbf v}\|<0.05$~m/s). The residual is the ego-motion-compensated Doppler~\cite{palffy2022vod}. It contains the radial velocity of a moving target, the noise, the projected error of $\hat{\mathbf v}$ and multipath, and it is near zero for a static target in both scans, so the residuals of a true correspondence agree. On true against random correspondences, the residual difference separates them by a factor of 23.5 at 12~Hz and 5.8 at 1 Hz, against 2.2 and 1.2 for the raw Doppler difference. The scale $\sigma=1.4826\,\mathrm{med}_i|e_i|$, clipped to $[0.10,0.15]$~m/s, is the median-absolute-deviation estimate~\cite{rousseeuw1993mad} of the residual spread of the static majority.

\textbf{Derivation of the weight.} For a static return, $e_i=\varepsilon_i+\mathbf n_i^\top(\hat{\mathbf v}-\mathbf v)$. Assuming zero-mean Gaussian Doppler noise, $z_i=e_i/\sigma\sim\mathcal N(0,1)$ and $p(e_i)=\sigma^{-1}\phi(z_i)$ with the standard normal density $\phi$. Dividing by the density at the mode cancels both constants:
\begin{equation}
\frac{p(e_i)}{p(0)}=\frac{\phi(z_i)}{\phi(0)}=\exp\!\Big(-\frac{z_i^2}{2}\Big)=\exp\!\Big(-\frac{e_i^2}{2\sigma^2}\Big)=w_i .
\label{eq:wderiv}
\end{equation}
The weight is thus an unnormalised Gaussian kernel, a relative likelihood rather than a probability that the return is static. It equals the Welsch M-estimator weight~\cite{zhang1997parameter}.

Unlike the hard inlier set often passed to registration~\cite{wu2024efear,guo2024dgro,jung2026radive}, $w_i$ discards no return. It is a consistency score, not a classification: a target moving tangentially to the beam has zero radial velocity~\cite{long2021fullvelocity}, so its residual cannot flag it as moving.

\subsection{Hybrid 37-D descriptor}
\label{sec:desc}
A return is one detected point of a scan (Section~\ref{sec:problem}). Stage~2 describes every return by a 37-D vector: the 33-D FPFH~\cite{rusu2009fpfh} of Open3D~0.18~\cite{zhou2018open3d}, which encodes the local shape, plus four \emph{radar channels}, namely the confidence $w_i$, the RCS $\rho_i$, the number of neighbours $n_{0.3}$ within 0.3~m and the height $z_i$. Each channel is z-scored with its mean and standard deviation over every tenth scan of the sequence. These statistics are computed from the sequence being evaluated rather than fixed beforehand. Because they include future scans, the evaluated pipeline is not causal. Fixing them beforehand from a different sequence (garden for cp, cp for all others) changes the mean translation error on the 37 windowed sets by at most 0.14~mm. The two blocks are L2-normalised separately and weighted equally ($\alpha=0.5$, Algorithm~\ref{alg:drg}, line~5). The radar channels change little for the same static return in the next scan but differ between returns: $w_i$ separates static from moving returns, $\rho_i$ strong from weak reflectors, $n_{0.3}$ isolated clutter from extended structure, and $z_i$, which the rotation-invariant FPFH removes, ground from elevated structure. The four channels change the correspondence set, not the pose (Table~\ref{tab:ablation}, rows A and C).

% PUBLISHED AS IS: the heading below contains a raw Unicode en-dash; on the 2018 TeX system used for the
% camera-ready it printed as "DopplerRCS Gating" (dash lost). Replace it by "Doppler--RCS" to print the dash.
\subsection{Mutual Nearest-Neighbour Matching and Doppler–RCS Gating}
\label{sec:gate}
% PUBLISHED AS IS: "Figure 2b , a" (space before the comma).
Putative correspondences are the mutual nearest neighbours in the 37-D space (k-d tree). As illustrated in Figure~\ref{fig:cues}b , a correspondence $(i,j)$ is kept if
\begin{equation}
|\rho_i-\rho_j|\le\tau_\rho=1\text{ dB}\quad\text{and}\quad|e_i-e_j|\le\tau_e=0.01\text{ m/s},
\label{eq:gate}
\end{equation}
and carries the weight of Algorithm~\ref{alg:drg}, line~9,
\begin{equation}
w_{ij}=\sqrt{w_i w_j}\,
\exp\!\Big(\!-\frac{(\rho_i-\rho_j)^2}{2\tau_\rho^2}\Big)
\exp\!\Big(\!-\frac{(e_i-e_j)^2}{2\tau_e^2}\Big),
\label{eq:wgate}
\end{equation}
whose three factors lie in $(0,1]$. The first, the geometric mean of the confidences $w_i$ and $w_j$ from Equation~\eqref{eq:weights}, is high only if both returns are static. The two Gaussians equal one for identical RCS and residuals, and their widths are the thresholds $\tau_\rho$ and $\tau_e$ of Equation~\eqref{eq:gate}, so a gated match keeps at least $e^{-1/2}\approx0.61$ of each. The gate decides whether a match is used, and Equation~\eqref{eq:wgate} decides how much it counts in the refinement. RCS depends on aspect angle, frequency and polarisation~\cite{knott2004rcs}, but the aspect of a static target changes little between frames, and radar odometry already treats RCS as nearly invariant between consecutive scans~\cite{huang2024perio,xiang2025vgcrio,guo2024dgro}. Section~\ref{sec:gatestats} measures this repeatability. Only the ego-compensated residual is gated, because the raw Doppler changes with the sensor motion, and its threshold is three to ten times the median residual difference of true matches. Both thresholds were set on this radar. The 1~dB RCS threshold depends on its RCS repeatability and may need re-tuning for other sensors.

\subsection{Geometric estimate}
\label{sec:geo}
The correspondence RANSAC~\cite{fischler1981ransac} of Open3D~\cite{zhou2018open3d} runs 40 seeded trials on $\mathcal C_g$, and each solution is refined by minimising the truncated Cauchy objective
\begin{equation}
\begin{split}
&\min_{\mathbf R,\mathbf t}\sum_{(i,j)\in\mathcal C_g} w_{ij}\,\rho_c(r_{ij}),\\
\rho_c(r) &=\begin{cases}\tfrac{c^2}{2}\log\!\big(1+r^2/c^2\big), & r\le r_{\max}\\ \text{const.}, & r>r_{\max}\end{cases}
\end{split}
\label{eq:cauchy}
\end{equation}
with $r_{ij}=\|\mathbf R\mathbf p_i+\mathbf t-\mathbf p_j\|$, by IRLS~\cite{holland1977irls} (Figure~\ref{fig:cues}c). Each correspondence receives the Cauchy weight~\cite{zhang1997parameter} $\omega_{ij}=w_{ij}/(1+r_{ij}^2/c^2)$, zero beyond $r_{\max}$, and the weighted least-squares problem is solved in closed form by SVD~\cite{arun1987} with the reflection correction of Umeyama~\shortcite{umeyama1991}. A hypothesis with $\|\mathbf t\|>5$~m or a roll or pitch above $10^\circ$ is discarded as implausible, and the identity is returned if no trial survives. This check is the only failure detection: a wrong but plausible estimate is not flagged. The trial with the most inliers gives $\mathbf R$ and $\mathbf t_{\rm geo}$. The pose is therefore computed by RANSAC followed by Cauchy-weighted IRLS alone. Unlike TEASER++, \meth{} does not search for the largest set of mutually consistent correspondences (a maximum clique), a step that can take exponential time in the worst case~\cite{yang2021teaser} and takes almost all of the TEASER++ runtime here (Section~\ref{sec:runtime}). RANSAC with Cauchy refinement reaches the same accuracy without it.

\subsection{Doppler translation fusion}
\label{sec:fusion}
Stage~1 gives the sensor velocity of each scan in its own frame. Integrating it over the interval by the trapezoidal rule~\cite{dlmf2026} gives
\begin{equation}
\mathbf t_{\rm dop}=\tfrac12\big(\hat{\mathbf v}_T+\mathbf R\hat{\mathbf v}_S\big)\Delta t ,
\label{eq:tdop}
\end{equation}
where $\hat{\mathbf v}_S$ and $\hat{\mathbf v}_T$ are the ego-velocities of the two scans and $\mathbf R$ from the geometric estimate brings $\hat{\mathbf v}_S$ into the target frame. We give each translation one fixed scalar standard deviation, $\sigma_v\Delta t$ for $\mathbf t_{\rm dop}$ and $\sigma_g$ for $\mathbf t_{\rm geo}$. If both errors were zero-mean, isotropic and independent, the minimum-variance linear unbiased combination would be the inverse-variance weighted mean~\cite[Sec.~1.5]{maybeck1979stochastic}
% PUBLISHED AS IS: Equation (8) ends with a comma although a new sentence follows.
\begin{equation}
\begin{split}
\mathbf t &=\omega\,\mathbf t_{\rm dop}+(1-\omega)\,\mathbf t_{\rm geo},\\
\omega &=\frac{(\sigma_v\Delta t)^{-2}}{(\sigma_v\Delta t)^{-2}+\sigma_g^{-2}}=\frac{1}{1+(\sigma_v\Delta t/\sigma_g)^2},
\end{split}
\label{eq:fusion}
\end{equation}
Only the translation is fused (Figure~\ref{fig:fusion}). The rotation $\mathbf R$ is taken unchanged from the minimiser of Equation~\eqref{eq:cauchy}. The isotropy and independence assumptions do not hold exactly. The Doppler velocity can be weakly observed in the vertical direction when the returns span a small elevation range, the geometric error grows along degenerate directions of the scene, and $\mathbf t_{\rm dop}$ is correlated with the registration because it uses $\mathbf R$. Equation~\eqref{eq:fusion} is therefore a fixed weighting, not a statistically optimal or covariance-aware fusion.

\textit{The two constants.} $\sigma_v=0.10$~m/s and $\sigma_g=0.03$~m are nominal values fixed before the evaluation. $\sigma_v$ matches the 0.04 to 0.14~m/s per-axis RMSE reported for RANSAC with a least-squares refit on motion-capture sequences~\cite{stironja2024rave}, and $\sigma_g$ the per-pair geometric error on the tuning sets. Only their ratio matters: equal weight falls at $\Delta t^\ast=\sigma_g/\sigma_v=0.3$~s. At 12~Hz ($\Delta t\approx0.083$~s), $\sigma_v\Delta t\approx0.008$~m, about a quarter of $\sigma_g$, so $\omega=0.93$: the fused translation is 93\,\% Doppler and 7\,\% geometry. At 1~s keyframes $\omega=0.08$, and the estimate is mostly geometric. Re-fusing the stored estimates over $\sigma_v\in[0.05,0.8]$~m/s and $\sigma_g\in[0.01,0.3]$~m places the nominal pair within 1.8\,\% of the best grid point on every sequence. The source block of Table~\ref{tab:everyscan} shows that at 12~Hz the Doppler translation alone is as accurate as the fusion. Registration still supplies the rotation, which also enters $\mathbf t_{\rm dop}$ through Equation~\eqref{eq:tdop}. At 12~Hz the geometric translation errs most along the direction of travel and the Doppler translation most vertically, so a covariance-aware weight could help.

%======================================================================
\section{Experimental Evaluation}
\label{sec:exp}

\subsection{Experimental setup}
\label{sec:setup}

\textbf{Data.} All experiments use NTU4DRadLM~\cite{zhang2023ntu4dradlm} (Oculii Eagle 4D radar, 12~Hz): handcart sequences carpark (cp, 246~m, 0.54~m/s), garden (339~m, 0.49~m/s) and nyl (1017~m, 1.06~m/s), and vehicle sequences loop1, loop2 and loop3 (6935~m, 4790~m and 4230~m at 5.1~m/s, 4.8~m/s and 6.7~m/s). Scans are the filtered per-frame clouds of 4DRadarSLAM~\cite{zhang2023fourdradarslam} in its Go-RIO version~\cite{yang2025gorio}, with Doppler and RCS kept bit-exact. cp, nyl and the loops are used at every scan ($\Delta t\approx0.083$~s) and garden at keyframes ($\Delta t\approx1$~s).

\textbf{Ground truth and metrics.} Ground truth is the dataset's LiDAR-visual-inertial (R2LIVE) trajectory, corrected by pose-graph optimisation~\cite{zhang2023ntu4dradlm}, sampled at 10~Hz in the released files and interpolated at the radar timestamps. A pair is evaluated only if both frames lie within 0.1~s of a ground-truth sample (0.15~s on nyl). The dataset gives no accuracy or radar time synchronisation for this ground truth, so millimetre-level per-pair differences over 83~ms cannot be shown to exceed its error. The radar stamp intervals also alternate long and short (lag-1 correlation $-0.92$ to $-0.99$). Ground truth is interpolated at these stamps and $\mathbf t_{\rm dop}$ uses the same $\Delta t$, which can favour \meth{} in per-pair TE. Only the $^\S$ cells use a timebase regularised by a local fit of stamp against frame index. With $\mathbf T_{err}=\mathbf T_{gt}\mathbf T^{-1}$, the per-pair errors are TE $=\|\mathbf t_{err}\|$ in metres and RE $=\arccos((\operatorname{tr}\mathbf R_{err}-1)/2)$ in degrees. Chained estimates (TUM format~\cite{sturm2012benchmark}) are scored with \texttt{evo\_rpe}~\cite{grupp2017evo} by the KITTI relative errors~\cite{geiger2012kitti}, $t_{rel}$ in \% and $r_{rel}$ in $^\circ$/m over 100~m to 800~m segments~\cite{kitti2013odomeval} (5~m to 20~m for the $^\S$ cells in Table~\ref{tab:traj}), not by the absolute trajectory error, which over long chains mainly reflects where the heading error accumulates.

\textbf{Baselines.}\vspace{-4pt}
{\setlength{\topsep}{0pt}\setlength{\partopsep}{0pt}\begin{itemize}\setlength{\itemsep}{0pt}\setlength{\parsep}{0pt}
\item \Tpp{}: voxel 0.1~m, the same FPFH radii as \meth{} (Algorithm~\ref{alg:drg}, line~5), mutual nearest neighbours, and TEASER++~\cite{yang2021teaser} with noise bound 0.30~m, exact maximum clique and GNC-TLS rotation.
\item \Pbase{}, i.e.\ without the Doppler--RCS gate and the Doppler fusion: the same descriptor as \meth{} with feature-matching RANSAC and weighted-Arun refinement.
% PUBLISHED AS IS: "paper ~\cite" (space before the tie gives a double gap).
\item APDGICP~\cite{zhang2023fourdradarslam} in the Go-RIO implementation with the same constants given in the paper ~\cite{yang2025gorio}. Being a local method, APDGICP is run from two start poses: $\mathbf R=\mathbf I$, $\mathbf t=\mathbf 0$ (from the identity) and $\mathbf R=\mathbf I$, $\mathbf t=\mathbf t_{\rm dop}$ of Equation~\eqref{eq:tdop} (from the Doppler guess).
\item RaFlow~\cite{ding2022raflow} and CAO-RONet~\cite{li2025caoronet} ($^\ddagger$ in Table~\ref{tab:everyscan}), retrained with the authors' code, losses and schedules on positions, Doppler and RCS.
\end{itemize}}\vspace{-2pt}
\noindent The networks are trained: on the first 90\,\% of loop1 (14\,393 pairs) and tested on loop2 and loop3 (their loop1 results are not reported, since loop1 is their training sequence), and on the first part of every sequence and tested on the last 20\,\% ($^\S$ in Table~\ref{tab:everyscan}: 1\,051, 1\,518 and 2\,249 pairs of cp, garden and nyl, garden at 12~Hz), RaFlow trained on the first 72\,\% and validated on the next 8\,\%, CAO-RONet trained on the first 65\,\% and validated on the next 15\,\% with 120-frame buffers.

\textbf{Protocols.} \emph{Windowed sets}: 37 sets of 30 consecutive pairs (nine cp, eight garden, five nyl, five per loop). All constants were fixed on three cp and two garden sets, which are among the 37 sets, so these sets are not held out. Seeds agree to $6\times10^{-4}$~m, so seed 42 is reported (1\,109 pairs), with win rates and the paired Wilcoxon test~\cite{wilcoxon1945} in Table~\ref{tab:everyscan}. \emph{Exhaustive sweeps}: all 51\,940 consecutive pairs of the six sequences, with a moving-block bootstrap~\cite{kunsch1989} (blocks of 20) for the median paired difference. \emph{Chained odometry}: $\mathbf P_{k+1}=\mathbf P_k\mathbf T_k$ with no back end.

\begin{table*}[t]
\centering
\caption{Translation error TE (m) and rotation error RE (degrees) on every consecutive pair of six sequences, and the windowed-set tests.}
\label{tab:everyscan}
\scriptsize
\setlength{\tabcolsep}{2.5pt}
{\renewcommand{\arraystretch}{0.9}%
\begin{tabular}{@{}l r r r r r r r r r r r r@{}}
\toprule
Method & \multicolumn{2}{c}{cp (5256)} & \multicolumn{2}{c}{garden (272)} & \multicolumn{2}{c}{nyl (11243)} & \multicolumn{2}{c}{loop1 (15992)} & \multicolumn{2}{c}{loop2 (11568)} & \multicolumn{2}{c}{loop3 (7609)} \\
\cmidrule(lr){2-3}\cmidrule(lr){4-5}\cmidrule(lr){6-7}\cmidrule(lr){8-9}\cmidrule(lr){10-11}\cmidrule(lr){12-13}
 & TE & RE & TE & RE & TE & RE & TE & RE & TE & RE & TE & RE \\
\midrule
\Tpp{} & 0.0261 & 0.223 & 0.1953 & 1.175 & 0.0335 & 0.237 & 0.1046 & \underline{0.102} & 0.1124 & 0.173 & 0.1099 & \underline{0.114} \\
\Pbase{} & 0.0270 & 0.209 & 0.0791 & 0.595 & 0.0372 & 0.247 & 0.1087 & 0.149 & 0.1138 & 0.185 & 0.1131 & 0.154 \\
APDGICP, identity init & 0.0351 & 0.192 & 0.0548 & 0.533 & 0.0329 & \underline{0.223} & 0.1052 & 0.107 & 0.1090 & 0.146 & 0.1088 & 0.119 \\
APDGICP, Doppler init & 0.0225 & 0.207 & 0.0520 & 0.533 & 0.0310 & 0.223 & \underline{0.0980} & 0.106 & 0.1039 & \underline{0.145} & \underline{0.1064} & 0.118 \\
RaFlow$^\ddagger$ & \tst{0.0487} & \tst{0.232} & \tst{\underline{0.0385}} & \tst{\underline{0.233}} & \tst{0.0816} & \tst{0.239} & -- & -- & 0.1302 & 0.224 & 0.1586 & 0.184 \\
CAO-RONet$^\ddagger$ & \tst{\underline{0.0150}} & \tst{\textbf{0.171}} & \tst{\textbf{0.0136}} & \tst{\textbf{0.183}} & \tst{\underline{0.0273}} & \tst{\textbf{0.207}} & -- & -- & \underline{0.0936} & 0.156 & 0.1077 & 0.140 \\
\midrule
\textbf{\meth{} (ours)} & \textbf{0.0135} & \underline{0.189} & 0.0554 & 0.555 & \textbf{0.0229} & 0.223 & \textbf{0.0736} & \textbf{0.101} & \textbf{0.0687} & \textbf{0.142} & \textbf{0.0778} & \textbf{0.114} \\
\midrule
\multicolumn{13}{@{}l}{\emph{Median TE / RE}} \\
\Tpp{} & 0.0162 & 0.157 & 0.0509 & 0.473 & 0.0267 & 0.189 & 0.0769 & \textbf{0.062} & 0.0868 & \textbf{0.084} & 0.0857 & \textbf{0.084} \\
\Pbase{} & 0.0199 & 0.175 & 0.0658 & 0.558 & 0.0300 & 0.208 & 0.0835 & 0.100 & 0.0928 & 0.128 & 0.0907 & 0.119 \\
APDGICP, identity init & 0.0302 & 0.158 & 0.0498 & 0.497 & 0.0275 & \underline{0.188} & 0.0769 & 0.067 & 0.0867 & \underline{0.089} & 0.0848 & \underline{0.088} \\
APDGICP, Doppler init & 0.0183 & 0.169 & 0.0482 & 0.489 & 0.0265 & \underline{0.188} & \underline{0.0736} & \underline{0.066} & 0.0801 & \underline{0.089} & \underline{0.0829} & \underline{0.088} \\
RaFlow$^\ddagger$ & \tst{0.0358} & \tst{0.205} & \tst{\underline{0.0325}} & \tst{\underline{0.197}} & \tst{0.0662} & \tst{0.202} & -- & -- & 0.1097 & 0.160 & 0.1390 & 0.146 \\
CAO-RONet$^\ddagger$ & \tst{\underline{0.0128}} & \tst{\textbf{0.143}} & \tst{\textbf{0.0119}} & \tst{\textbf{0.160}} & \tst{\underline{0.0201}} & \tst{\textbf{0.166}} & -- & -- & \underline{0.0725} & \underline{0.089} & 0.0836 & 0.110 \\
\midrule
\textbf{\meth{} (ours)} & \textbf{0.0104} & \underline{0.156} & 0.0459 & 0.473 & \textbf{0.0164} & \underline{0.188} & \textbf{0.0487} & \textbf{0.062} & \textbf{0.0447} & \textbf{0.084} & \textbf{0.0532} & \textbf{0.084} \\
\midrule
\multicolumn{13}{@{}l}{\emph{Source of the translation gain: mean TE with the fusion of Eq.~\eqref{eq:fusion} moved between methods (RE unchanged)}} \\
\quad \meth{} before fusion & 0.0184 & & 0.0562 & & 0.0312 & & 0.1047 & & 0.1097 & & 0.1099 & \\
\quad Doppler $\mathbf t_{\rm dop}$ alone & 0.0135 & & 0.0602 & & 0.0230 & & 0.0702 & & 0.0675 & & 0.0767 & \\
\quad APDGICP, Doppler init $+$ \eqref{eq:fusion} & 0.0135 & & 0.0515 & & 0.0228 & & 0.0710 & & 0.0680 & & 0.0777 & \\
\midrule
\multicolumn{13}{@{}l}{\emph{\meth{} against \Tpp{}: share of the same pairs with the strictly lower error, on the windowed sets of Section~\ref{sec:setup}}} \\
\quad better, every pair (\%) & 80 & 51 & 54 & 56 & 76 & 52 & 81 & 52 & 86 & 52 & 86 & 51 \\
\quad better, windowed (\%) & 79 & 50 & 51 & 57 & 65 & 51 & 80 & 55 & 95 & 54 & 93 & 51 \\
\quad windowed, Wilcoxon $p$ & $<\!10^{-25}$ & 0.85 & 0.17 & $<\!10^{-3}$ & $<\!10^{-4}$ & 0.98 & $<\!10^{-14}$ & 0.48 & $<\!10^{-23}$ & 0.18 & $<\!10^{-22}$ & 0.30 \\
\bottomrule
\end{tabular}}
\tabnote{Seed 42. Top: means, then medians of the same pairs. \textbf{Best} in bold, \underline{second best} underlined. Source block: Eq.~\eqref{eq:fusion} applied offline to stored estimates, not ranked. $^\ddagger$learned, retrained on this dataset. --: trained on loop1. $^\S$last 20\,\% only, garden at 12~Hz, regularised timebase (Section~\ref{sec:setup}), other pairs than the rest of the column, ranked with it.}
\end{table*}

\subsection{Empirical basis of the gate}
\label{sec:gatestats}

% PUBLISHED AS IS: "189 untouched garden pairs" (6 x 30 - 1 = 179 by the paper's own counts; check the timing log).
This subsection tests the sensor property behind claim~(ii). For returns that the ground-truth motion maps within 0.1~m of a return in the next frame, the reported RCS is bit-identical for 85\,\% (cp) and 88\,\% (garden), against 0.1\,\% for random pairs, and for 32\,\% and 53\,\% after 1~s, as the aspect dependence of RCS predicts~\cite{knott2004rcs}. The points are not copies: position and raw Doppler are never bit-identical. The Oculii point cloud accumulates several frames~\cite{huai2025snail}, which may explain the repeat, but we have not verified this. The last two rows of Table~\ref{tab:ablation} show what the gate does to the mutual-NN matches. At 12~Hz it keeps over 99\,\% of them, as almost all are correct. On 1~s keyframes it removes about a fifth, raises precision from about 58\,\% to 70\,\% and shortens registration from 0.91 to 0.53~s per pair on the 189 untouched garden pairs. The pose does not change (rows B and C).

\subsection{Registration accuracy}
\label{sec:full}

\textbf{Windowed sets.} The last two rows of Table~\ref{tab:everyscan} pool the 37 windowed sets of each sequence (claims (i), (iii) and (iv)). \meth{} has a lower mean translation error than \Tpp{} on 33 of the 37 sets. At 12~Hz the paired test favours it on every sequence, and rotation ties. On the garden keyframes translation ties and rotation favours \meth{}. Before fusion, \meth{} is within 0.0005~m of \Tpp{} at 12~Hz. One gap-spanning garden pair (5.9~s dropout) is excluded.

\textbf{Every consecutive pair.} Over whole sequences (claims (i) and (iv)), and leaving aside the $^\S$ cells, \meth{} has the lowest mean translation error on five of six sequences and the lowest median on all six. The exception is garden, where the fusion weight is only 0.08. The bootstrap interval of the median paired difference to \Tpp{} excludes zero on nyl and cp and contains it on garden ([-8.6, -7.1], [-4.9, -3.9] and [-4.1, +1.0]~mm). In rotation the medians of \meth{} and \Tpp{} agree to within 0.001 degrees on every sequence. The lower mean of \meth{} comes from six gap-spanning \Tpp{} pairs above 45 degrees. A mean over thousands of pairs is dominated by such outliers, and without them the two means tie within 0.0005 degrees at 12~Hz.

The source block of Table~\ref{tab:everyscan} separates the two translations. Before fusion, \meth{} is about as accurate as \Tpp{}, and less accurate than APDGICP from the Doppler guess on the loops. At 12~Hz the Doppler translation alone is at least as accurate as the fused one, and Equation~\eqref{eq:fusion} applied offline to the stored APDGICP estimates gives the accuracy of \meth{}, or better on loop1 and loop2. The translation margin therefore reflects the fusion, not a better registration. APDGICP from the Doppler guess uses $\mathbf t_{\rm dop}$ only as an initial guess.

Among the learned methods, CAO-RONet is second in mean translation error on loop2 and third on loop3, and RaFlow is last. On the handcart test pairs ($^\S$) CAO-RONet has a 2\,\% to 16\,\% higher translation error than \meth{} and a rotation error within 4\,\% of it. Published results of both networks retrained on loop1 of this dataset show them far behind APDGICP (26\,\% to 78\,\% against 4\,\% relative translation error, Table~I of Han \etal~\shortcite{han2026equiro}), so their gap to \meth{} is not an artefact of our setup. Trained on the first part of every sequence, CAO-RONet beats \meth{} in translation on the last 20\,\% of the three loops.

\subsection{Ablation}
\label{sec:ablation}

\begin{table}[t]
\centering
\caption{Ablation of \meth{} on the twelve untouched windowed sets (359 pairs).}
\label{tab:ablation}
\scriptsize
\setlength{\tabcolsep}{3.28pt}
\resizebox{\columnwidth}{!}{%
\begin{tabular}{@{}l l r r r r@{}}
\toprule
 & & \multicolumn{2}{c}{cp sets 4--9, 12 Hz} & \multicolumn{2}{c}{garden sets 3--8, 1 s} \\
\cmidrule(lr){3-4}\cmidrule(lr){5-6}
 & Configuration & TE (mm) & RE ($^\circ$) & TE (mm) & RE ($^\circ$) \\
\midrule
 & \Tpp{} & 18.4 & 0.198 & 56.2 & 0.532 \\
 & \Pbase{} & 27.6 & 0.216 & 79.7 & 0.595 \\
\midrule
A & 33-D FPFH, gate & 18.2 & 0.198 & 56.2 & 0.522 \\
B & 37-D, no gate & 18.2 & 0.198 & 55.9 & 0.521 \\
C & 37-D, gate & 18.2 & 0.198 & 56.0 & 0.521 \\
D & C, Huber for Cauchy & 18.2 & 0.198 & 56.0 & 0.521 \\
E & C, 3-NN for mutual NN & 18.2 & 0.198 & 55.6 & 0.520 \\
F & C, feature-RANSAC backend & 18.2 & 0.198 & 56.5 & 0.521 \\
G & A $+$ fusion & 12.2 & 0.198 & 55.0 & 0.522 \\
H & B $+$ fusion & 12.2 & 0.198 & 54.8 & 0.521 \\
I & \textbf{C $+$ fusion (\meth{})} & 12.2 & 0.198 & 54.9 & 0.521 \\
J & I $+$ dense refinement & 12.2 & 0.198 & 54.7 & 0.521 \\
K & I, REVE for Soft-REVE & 12.2 & 0.198 & 54.7 & 0.521 \\
\midrule
 & matches kept by the gate (\%) & \multicolumn{2}{c}{99.6} & \multicolumn{2}{c}{79.3} \\
 & precision, B / C (\%) & \multicolumn{2}{c}{97.6 / 97.8} & \multicolumn{2}{c}{58.4 / 69.6} \\
\bottomrule
\end{tabular}}
\tabnote{Seed 42, garden dropout pair excluded. Not used for tuning. The two tuning sets give the same conclusions. A--K: mutual NN, gate and Cauchy IRLS unless stated. Fusion: Eq.~\eqref{eq:fusion}. Last rows: matches kept by the gate, and matches with ground-truth residual below 0.3~m without (B) and with (C) it.}
\end{table}

\begin{figure*}[t]
\centering
\includegraphics[width=\textwidth]{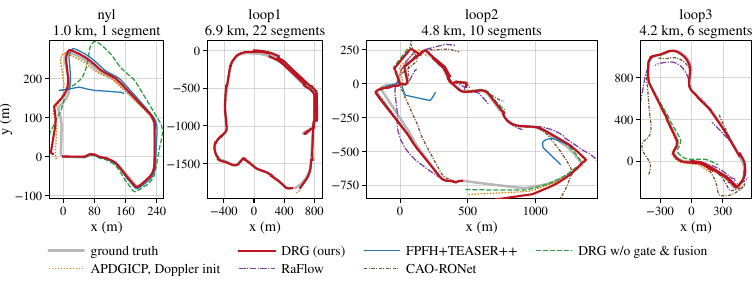}
\caption{Chained scan-to-scan estimates of every method on the longest handcart sequence and the three vehicle sequences, with no keyframing, smoothing or loop closure. Each segment starts at the ground-truth pose of its first scan, so the drift inside a segment is front-end drift alone. Methods that diverge leave the panel.}
\label{fig:traj}
\end{figure*}

% PUBLISHED AS IS: "The two tuning sets" (the paper has five tuning sets elsewhere; check which is meant).
Table~\ref{tab:ablation} supports claims (i) to (iii) on the twelve windowed sets that were not used for tuning (cp sets 4 to 9, garden sets 3 to 8). The two tuning sets give the same conclusions. Replacing the feature-matching RANSAC of \Pbase{} by explicit mutual-NN correspondences, correspondence RANSAC and Cauchy IRLS (row B) closes the gap to \Tpp{}. The Doppler fusion (C to I) lowers the 12~Hz error by a third and leaves the keyframes almost unchanged, as~\eqref{eq:fusion} predicts. The gate (B to C) does not move the pose: with over a thousand correspondences, RANSAC tolerates the lower inlier fraction, and the Cauchy refinement absorbs the rest. The Huber weight~\cite{zhang1997parameter} (D), one-to-many matching (E), the backend of \Pbase{} (F), a dense RCS-gated refinement (J), REVE in place of Soft-REVE (K) and the 33-D descriptor (A, G) change little.

\subsection{Drift of the chained scan-to-scan estimates}
\label{sec:traj}

\begin{table*}[!t]
\centering
\caption{Trajectory-level KITTI relative errors of the chained per-pair estimates of Table~\ref{tab:everyscan}.}
\label{tab:traj}
\scriptsize
\setlength{\tabcolsep}{3pt}
{\renewcommand{\arraystretch}{0.9}%
\begin{tabular}{@{}l r r r r r r r r r r r r@{}}
\toprule
Method & \multicolumn{2}{c}{cp} & \multicolumn{2}{c}{garden} & \multicolumn{2}{c}{nyl} & \multicolumn{2}{c}{loop1} & \multicolumn{2}{c}{loop2} & \multicolumn{2}{c}{loop3} \\
\cmidrule(lr){2-3}\cmidrule(lr){4-5}\cmidrule(lr){6-7}\cmidrule(lr){8-9}\cmidrule(lr){10-11}\cmidrule(lr){12-13}
 & $t_{rel}$ & $r_{rel}$ & $t_{rel}$ & $r_{rel}$ & $t_{rel}$ & $r_{rel}$ & $t_{rel}$ & $r_{rel}$ & $t_{rel}$ & $r_{rel}$ & $t_{rel}$ & $r_{rel}$ \\
\midrule
\multicolumn{13}{@{}l}{\emph{Chained scan-to-scan estimates of every consecutive 12 Hz scan (garden: keyframes), no keyframing, smoothing or loop closure}}\\
\Tpp{} & 3.44 & \underline{0.0466} & 9.64 & 0.4372 & 12.65 & 0.1465 & 11.67 & \textbf{0.0296} & 21.23 & 0.1236 & 9.51 & \underline{0.0241} \\
\Pbase{} & \underline{2.65} & 0.0782 & \textbf{5.28} & 0.0821 & 7.60 & 0.0400 & 12.07 & 0.0413 & 11.16 & 0.0324 & 10.27 & 0.0354 \\
APDGICP, identity init & 62.05 & 0.3755 & \underline{5.93} & \textbf{0.0519} & 7.26 & 0.0249 & 10.77 & 0.0336 & 8.31 & 0.0267 & 8.15 & 0.0268 \\
APDGICP, Doppler init & 32.66 & 1.1575 & 6.29 & \underline{0.0540} & \textbf{4.11} & \textbf{0.0215} & \underline{9.31} & 0.0324 & \underline{7.92} & \underline{0.0255} & \underline{7.91} & 0.0272 \\
RaFlow$^\ddagger$ & \tst{53.65} & \tst{3.2837} & \tst{70.40} & \tst{3.1981} & \tst{52.10} & \tst{0.7358} & -- & -- & 33.34 & 0.1932 & 23.99 & 0.1473 \\
CAO-RONet$^\ddagger$ & \tst{10.70} & \tst{0.6906} & \tst{10.60} & \tst{0.7172} & \tst{6.25} & \tst{0.3069} & -- & -- & 18.85 & 0.0695 & 18.68 & 0.0712 \\
\textbf{\meth{} (ours)} & \textbf{1.55} & \textbf{0.0465} & 6.56 & 0.0761 & \underline{5.83} & \underline{0.0225} & \textbf{9.03} & \underline{0.0298} & \textbf{7.30} & \textbf{0.0242} & \textbf{5.94} & \textbf{0.0240} \\
\bottomrule
\end{tabular}}
\tabnote{$t_{rel}$ in \%, $r_{rel}$ in $^\circ$/m. Estimates chained with no keyframing, smoothing or loop closure. \textbf{Best} in bold, \underline{second best} underlined. Marks as in Table~\ref{tab:everyscan} ($^\S$: drift over 5 to 20~m segments of the test part).}
\end{table*}

Chaining the per-pair estimates with no back end tests claim~(iv) (Table~\ref{tab:traj}, Figure~\ref{fig:traj}). On cp the per-pair margin appears in the drift, while both APDGICP variants diverge. On nyl \meth{} drifts less than \Tpp{} but more than APDGICP from the Doppler guess, despite that method's higher per-pair error: APDGICP has the lower rotation drift there, and over a kilometre heading consistency matters more than per-pair translation. On the garden keyframes, where the prior is off, \Pbase{} and APDGICP drift less than \meth{}. On each loop \meth{} has the lowest translation drift of the methods not trained on it. The loop2 value of \Tpp{} is due to three gap-spanning pairs. Rotation drift ties between \meth{}, \Tpp{} and APDGICP wherever no gap-spanning pair occurs.

\subsection{Runtime}
\label{sec:runtime}

On the same 20 cp pairs and one core of an Intel Xeon E-2488, \Tpp{} takes 7.86~s per pair and \meth{} 3.77~s, of which RANSAC and refinement take 3.53~s. \Pbase{} takes 2.26~s, and APDGICP, a local method that needs a prior pose, 0.04~s. Re-timed on a second machine (AMD EPYC 9374F), \Tpp{} spends almost all of its time in the maximum-clique stage, whose clique holds about 95\,\% of the 2\,500 correspondences. Its heuristic clique modes give the same estimates in the same time. Skipping the clique stage gives the same accuracy at 12~Hz on all windowed sets in 0.50~s per pair, but not on the 1~s keyframes. With one RANSAC trial instead of 40, \meth{} returns the same estimates on all 1\,109 windowed pairs in 0.38~s instead of 5.05~s per pair. Our single-threaded Python implementation runs offline. Even with one trial it is three to five times slower than the 83~ms frame period, so online use needs a compiled implementation, which we have not built.

%======================================================================
\section{Conclusion and Limitations}
\label{sec:discussion}
This paper presented \meth{}, a training-free registration method for consecutive 4D radar scans that uses Doppler velocity and RCS. On handcart and vehicle sequences of one radar, \meth{} has a lower translation error than \Tpp{}, the APDGICP front end and two retrained learned networks, except where a network is trained and tested within the same sequences. In rotation it matches the best geometric method once the gap-spanning pairs are set aside. The translation gain comes from the Doppler translation fused at frame rate, not from the gate or a better registration: given the same fusion, APDGICP matches or beats it. Its correspondence backend, RANSAC with Cauchy IRLS, matches the accuracy of \Tpp{} without the maximum-clique search of TEASER++.

\textit{Limitations and future work.} The gate raises correspondence precision and shortens registration on keyframes, but it does not move the pose or reduce failures. The Doppler prior helps only at frame rate. At 1~s keyframes \meth{} reduces to its correspondence backend and loses in drift. The fusion uses a fixed isotropic weight, although the errors are anisotropic and correlated through $\mathbf R$. The evidence covers one radar, so transfer is shown across sequences and platforms but not across sensors, and the 1~dB threshold is tied to this radar's RCS repeatability. The learned baselines were retrained and tested within one dataset, dynamic objects are handled only implicitly, the implementation runs offline, and only a plausibility check guards against failures. Future work will test \meth{} on other radars, e.g.\ SNAIL-Radar~\cite{huai2025snail}, compare it with Doppler ICP, Doppler Correspondence and RaDiVe, and replace the fixed weight by a covariance-aware fusion.

{
\bibliographystyle{named}
\bibliography{refs}}

\end{document}